\documentclass[letterpaper]{article} 
\usepackage[preprint]{aaai2027_arxiv}  
\usepackage[hyphens]{url}  
\usepackage{graphicx} 
\usepackage{natbib}  
\usepackage{caption} 
\usepackage{algorithm}
\usepackage{algorithmic}
\usepackage{multirow}
\usepackage{amssymb}
\usepackage{amsmath}
\usepackage{threeparttable}
\usepackage{pifont}
\usepackage{url}
\usepackage{newfloat}
\usepackage{listings}
\DeclareCaptionStyle{ruled}{labelfont=normalfont,labelsep=colon,strut=off} 
\floatstyle{ruled}
\newfloat{listing}{tb}{lst}{}
\floatname{listing}{Listing}

\usepackage{booktabs}

\title{High Dynamic Range Video Quality Assessment: A Large Scale Benchmark Dataset and a Full-reference Method}

\author{
	Zhaoyi Tian\textsuperscript{\rm 1}\equalcontrib,
	Zihao Zhou\textsuperscript{\rm 1}\equalcontrib,
	Jingyi Cai\textsuperscript{\rm 1},
	Feifeng Wang\textsuperscript{\rm 1},
	Yao Zhu\textsuperscript{\rm 1},
	Shiwei Wang\textsuperscript{\rm 2},
	Xiangyu Hu\textsuperscript{\rm 1},
	Liquan Shen\textsuperscript{\rm 1}\corresponding
}

\affiliations{
	\textsuperscript{\rm 1}School of Communication and Information Engineering, Shanghai University\\
	\textsuperscript{\rm 2}Huawei Technologies Ltd.\\
	\{kinda, zihao\_zhou, txcjy, wff0520, yaozhu\}@shu.edu.cn,wangshiwei21@huawei.com, arhu314@shu.edu.cn,\\
	 jsslq@163.com
}

\usepackage{hyperref}

\begin{document}

	\maketitle
	
	\begin{abstract}
		Existing HDR VQA datasets suffer from limited scale and incomplete distortion coverage, as they mainly focus on distribution-stage degradations while neglecting acquisition distortions caused by camera-specific log transfer characteristics and reconstruction artifacts introduced by SDR-to-HDR conversion, thereby limiting the development of robust and generalizable HDR VQA models. To address this gap, we construct a large-scale and high-quality HDR video quality assessment dataset that covers multiple realistic distortion sources. Specifically, the dataset contains 300 pristine HDR videos and 1,800 distorted videos, spanning distribution distortions caused by compression and resolution reduction, acquisition distortions arising from camera-specific imaging capabilities, and reconstruction distortions introduced by SDR-to-HDR reconstruction. Furthermore, we propose a full-reference end-to-end model for HDR-VQA, comprising a Patch-aware Spatio-Temporal Quality Module (PaS-QM) and a Global Spatio-Temporal Quality Module (GloST-QM).
		PaS-QM integrates a bidirectional Patch Attention-LSTM with spatial-temporal attention aggregation to characterize patch-level distortions arising from HDR reconstruction and compression.
		GloST-QM models spatio-temporal dependencies over a global patch grid and performs global quality aggregation to characterize global distortions arising from HDR reconstruction and resolution reduction.
		Extensive experiments demonstrate the superiority of both the proposed dataset and our method. Proposed dataset and code will be released in \href{https://github.com/sdkinda/HDRVQD_AAAI27}{https://github.com/sdkinda/HDRVQD}.  
		
	\end{abstract}
	
	
	\section{Introduction}
	High Dynamic Range (HDR) video has become a mainstream format on major streaming platforms. By leveraging higher bit-depth representations, wide color gamuts (e.g., BT.2020 (ITU-R 2018)), and perceptually uniform transfer functions (PQ or HLG), HDR preserves highlight and shadow details beyond the capability of Standard Dynamic Range (SDR), providing more immersive visual experiences. However, the complex HDR pipeline involving acquisition, distribution, and post-processing stages can introduce diverse quality degradations, highlighting the need for accurate perceptual quality assessment of HDR videos.
	
\begin{figure}[!t]
		\centering
		\includegraphics[width=\linewidth]{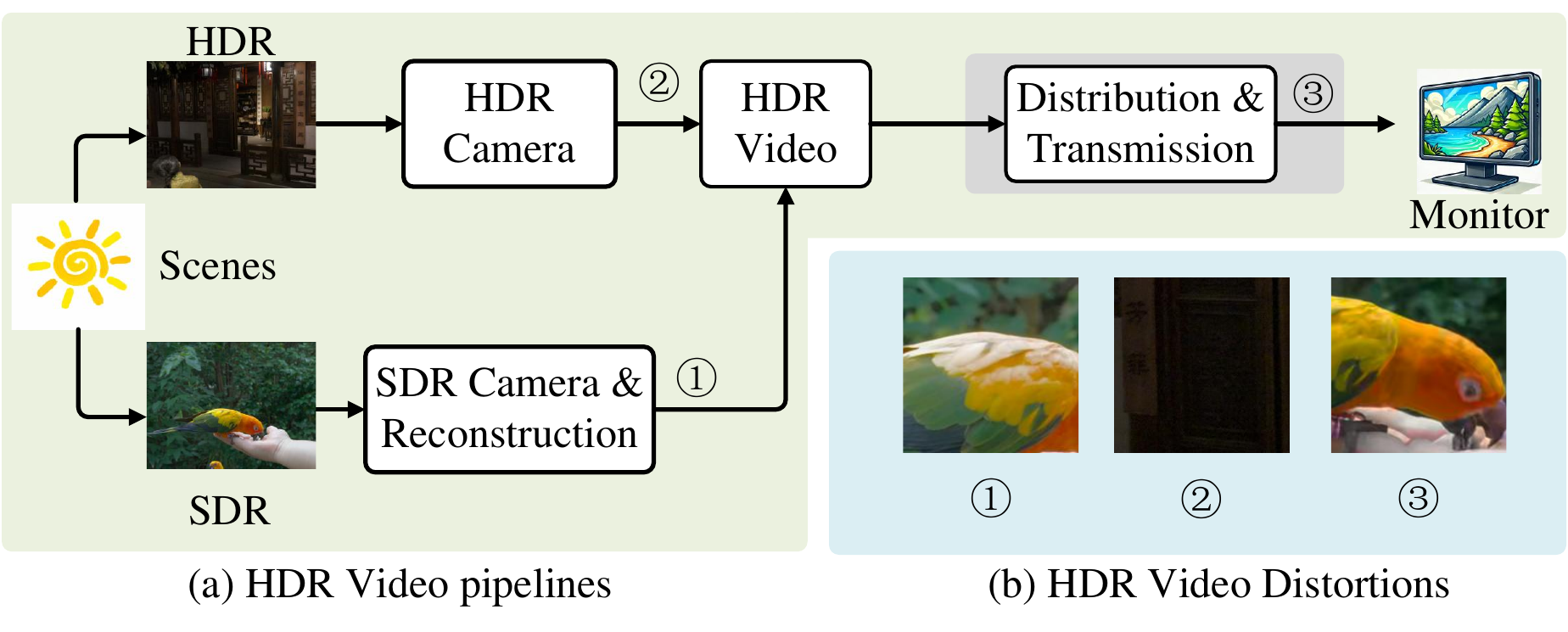}
		\caption{Different HDR video acquisition pipelines and various HDR distortions. The distortion types of proposed dataset consists of \ding{192}\ding{193}\ding{194}, while existing dataset only contains \ding{194}. }  
		\label{fig:pipeline}
	\end{figure}

	Quality degradation can arise throughout the HDR video pipeline.  As illustrated in Fig.~\ref{fig:pipeline}, (i) At the \emph{acquisition stage}, differences in camera imaging characteristics and log transfer curves/formats may introduce content-dependent color, luminance, and exposure distortions during HDR conversion. (ii) At the \emph{distribution stage}, downscaling and compression with codecs such as HEVC, VVC, and AV1 lead to resolution loss and compression artifacts. (iii) At the \emph{post-processing stage}, SDR-to-HDR reconstruction may produce prediction errors, halos, and exposure inconsistencies. Despite these diverse distortion sources, existing HDR VQA studies have focused mainly on distribution-stage degradations, while acquisition- and reconstruction-induced distortions remain largely underexplored.
	
	A major limitation in advancing HDR VQA is the lack of comprehensive datasets that capture the diverse distortions arising throughout the HDR video pipeline. Existing subjective HDR VQA datasets have explored compression, scaling, cross-dynamic-range comparison, user-generated content, and learning-based codecs~\cite{shang22,Ebenezer23,11084488,10647927,10031193,chen25,11396824,tian2025}. However, they remain dominated by distribution-stage distortions, with limited coverage of acquisition- and reconstruction-induced degradations, and their relatively small scale further restricts distortion diversity and data-driven model development.
	
	Against the backdrop of limited HDR VQA datasets, the development of objective quality assessment algorithms has progressed slowly. Existing full-reference HDR VQA methods can be broadly divided into two categories: 1) perceptual models that explicitly characterize the human visual system, such as \mbox{HDR-VDP-2}~\cite{vdp2}, \mbox{HDR-VQM}~\cite{narwaria2015hdrvqm}, and \mbox{ColorVideoVDP}~\cite{ColorVideoVDP}; and 2) distortion-specific models primarily designed for compressed or user-generated HDR content, such as \mbox{HDR-MAX}~\cite{10105991}, \mbox{HDR-ChipQA}~\cite{EBENEZER2024117191}, and \mbox{HIDRO-VQA}~\cite{10495705}. Nevertheless, these methods are largely developed and validated on distribution-centric datasets, limiting their generalization to acquisition- and reconstruction-induced distortions across the HDR pipeline.
	
	To address these gaps, we construct a new large-scale HDR video quality assessment dataset, denoted as \textbf{HDRVQD}, that systematically covers distortion variations across the entire HDR pipeline. Specifically, HDRVQD contains 300 pristine HDR10 videos and 1,800 distorted videos generated from three complementary sources of degradation: (i) \emph{acquisition-stage} distortions arising from camera-specific imaging capabilities; (ii) \emph{distribution-stage} distortions caused by compression and resolution reduction; and (iii) \emph{reconstruction-stage} distortions introduced by SDR-to-HDR up-conversion. In total, we collect 37,800 reliable subjective quality ratings, with 18 valid ratings per video, providing a richer and more balanced resource than existing datasets for both training and benchmarking. Extensive analyses of the dataset further reveal that (i) acquisition- and reconstruction-induced distortions are non-negligible and are inadequately predicted by existing objective metrics, and (ii) modeling distortion diversity across the entire HDR pipeline is essential for accurate perceptual quality prediction.
	
	Furthermore, we propose an end-to-end full-reference method for HDR VQA. As analyzed in the supplementary material, HDR video distortions manifest as local artifacts induced by SDR-to-HDR reconstruction and transmission, global color shifts, and temporally discontinuous quality variations. Based on these observations, we propose a Patch-aware Spatio-Temporal Quality Module (PaS-QM) and a Global Spatio-Temporal Quality Module (GloST-QM). PaS-QM captures fine-grained distortions through bidirectional patch-wise temporal modeling and spatial-temporal aggregation, while GloST-QM models global spatial-temporal dependencies to characterize video-level degradations. Together, they provide complementary local and global representations for HDR quality assessment.
	
	The main contributions of this work are summarized as follows:
	\begin{itemize}
		\item We construct \textbf{HDRVQD}, a large-scale subjective HDR VQA dataset comprising 300 pristine and 1,800 distorted HDR videos with 37,800 reliable ratings, which, for the first time, jointly covers acquisition, distribution, and reconstruction distortions across the HDR pipeline.
		\item We propose an end-to-end full-reference HDR VQA method comprising PaS-QM, which captures fine-grained patch-level distortions, and GloST-QM, which models global spatio-temporal quality variations, enabling complementary local and global quality prediction.
		\item Extensive experiments validate the effectiveness of our HDRVQD and the proposed HDR VQA method. We also benchmark representative VQA algorithms on HDRVQD, providing useful insights for future HDR VQA research.
	\end{itemize}
	
	\section{Related Work}
	\subsection{HDR Video Quality Assessment Datasets}
	With the advancement of HDR technologies, several subjective HDR image and video quality datasets have been developed. Early studies mainly focused on HDR images, examining distortions introduced by tone mapping, compression, exposure variation, multi-exposure fusion, and SDR-to-HDR reconstruction~\cite{Narwaria13,Narwaria14,Valenzise14,Korshunov15,zerman17,Mikhailiuk22,zhou25}. Representative datasets include UPIQ~\cite{Mikhailiuk22} and HDRQAD~\cite{zhou25}, which provide broader coverage of HDR image distortions and support the evaluation of objective HDR IQA metrics.
	
	For HDR video, recent efforts have introduced a variety of HDR-specific VQA datasets. \mbox{Shang}~\cite{shang22} proposed the \mbox{LIVE-HDR} VQA dataset containing 310 distorted videos created from 31 reference contents that have been distorted by compression and aliasing. \mbox{LIVE-HDRvsSDR}~\cite{Ebenezer23} further investigated perceptual preferences by including both HDR and SDR versions of the same content, using absolute category rating to collect user perception scores from 67 viewers across three display devices. \mbox{Athar}~\cite{Athar19} and \mbox{Shang}~\cite{10031193} studied the subjective quality of UHD-HDR-WCG videos and HDR sports content, respectively. To better capture subtle perceptual differences between HDR and SDR videos, \mbox{Chen}~\cite{chen25} used pairwise comparison~\cite{bt500} and active sampling~\cite{9412676} to collect approximately 22,000 pairwise comparisons and scaled them into Just-Objectionable Difference (JOD) scores from 960 videos derived from 54 diverse source sequences in a HDRSDR-VQA data. \mbox{Wang}~\cite{11396824} and \mbox{Tian}~\cite{tian2025} further extended the study of HDR video quality to learning-based compression scenarios, providing large-scale subjective benchmarks for HDR video compression.
	
	However, existing HDR VQA datasets suffer from two important limitations. First, the distortions are predominantly introduced at the distribution stage, i.e., compression and resolution reduction, while the impact of acquisition-stage camera log transfer curves and reconstruction-stage SDR-to-HDR conversion has been largely ignored. Second, the scale of available subjective labels remains limited, which constrains the training of robust data-driven objective HDR VQA models.
	\begin{figure*}[!t]
		\centering
		\includegraphics[width=\textwidth]{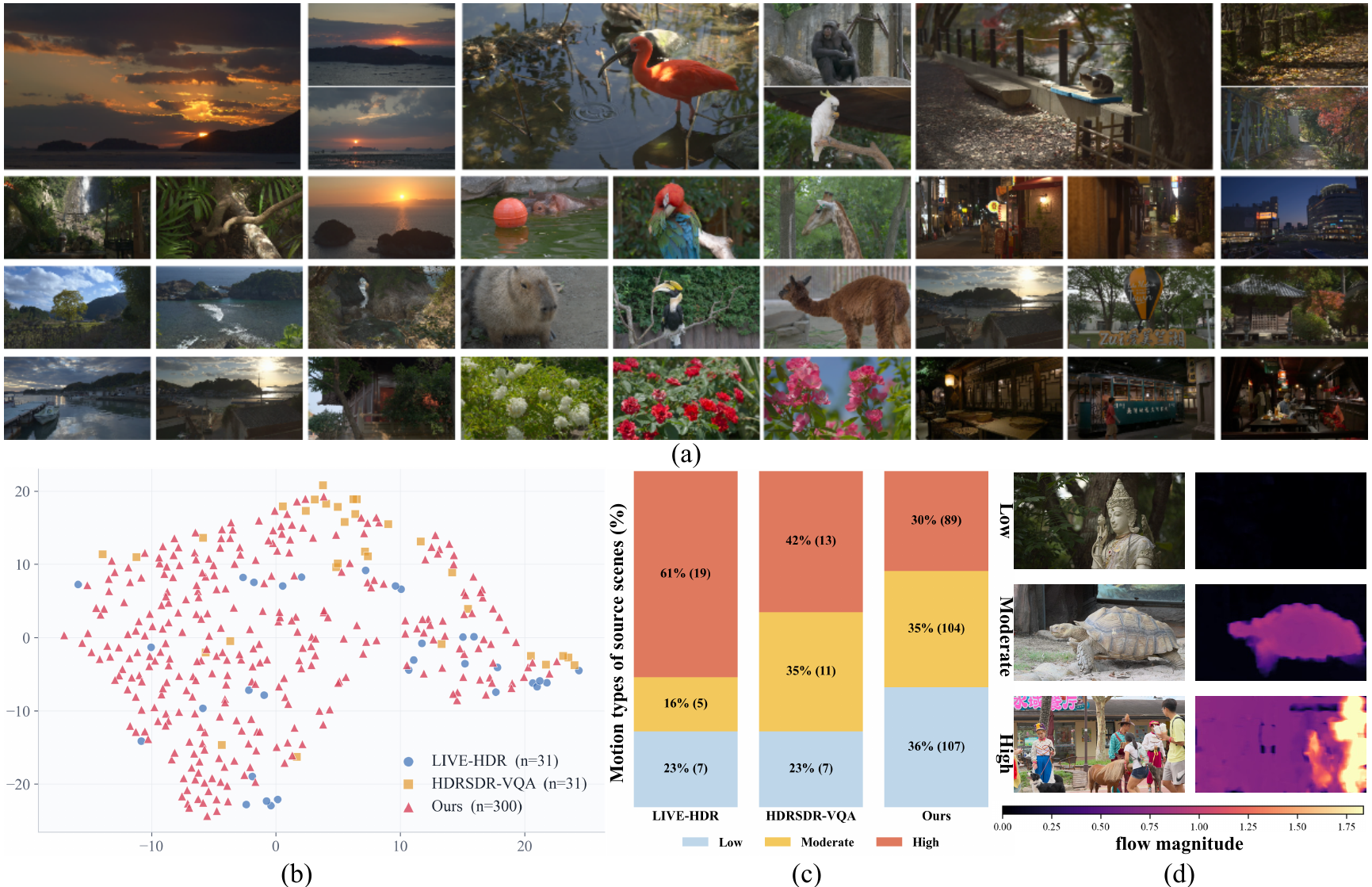}
		\vspace{-0.6cm}
		\caption{Content characterization of HDRVQD source sequences.
			(a) Representative tone-mapped source contents.
			(b) Joint t-SNE visualization showing the broader and denser content coverage of HDRVQD compared with LIVE-HDR and HDRSDR-VQA.
			(c) Motion-level distributions, where HDRVQD provides more balanced coverage of low-, moderate-, and high-motion contents.
			(d) Representative frames and optical-flow magnitude maps for different motion levels.}
		\label{fig:dataset_analysis}
		\vspace{-8pt}
	\end{figure*}
	
	\subsection{HDR Video Quality Assessment Methods}
	Existing HDR quality assessment methods can be broadly divided into three categories: full-reference (FR), no-reference (NR), and extended low-dynamic-range (LDR) metrics.
	
	\textit{FR HDR VQA methods} extend classical visual-difference predictors to high luminance ranges. \mbox{HDR-VDP-2}~\cite{vdp2} proposed a calibrated visual metric for predicting visibility (discrimination) and quality (mean-opinion score) in all luminance conditions by combining a multi-scale model of visual contrast sensitivity with a model of local adaptation. \mbox{HDR-VQM}~\cite{narwaria2015hdrvqm} designed a computationally tractable objective measure specifically targeting HDR video by combining HDR-aware signal preprocessing, transformation, and subsequent temporal quality pooling. \mbox{ColorVideoVDP}~\cite{ColorVideoVDP} further extended the VDP framework to jointly model spatial, temporal, and color differences for HDR image and video quality assessment, achieving state-of-the-art performance across a wide range of HDR and SDR distortion types.
	\begin{table*}[t]
		\centering
		\caption{Characteristic comparisons among our HDRVQD, LIVE-HDR, HDRSDR-VQA.}
		\label{tab:distortion_comparison}
		\begin{tabular}{ccccccc}
			\toprule[2pt]
			Dataset & Raw videos& Count& Subjective Ratings& Distortion Types & Capture Logs & Capture Formats   \\
			LIVE-HDR&31&310&above 20000&C,S &Slog-3&SONY RAW \\
			HDRSDR-VQA&31&279&22000&C,S&NLOG&NRAW \\ 
			Ours&300& 2100&37800&C,S,R&Slog-3,NLOG&H.265,NRAW,ProRes\\
			\bottomrule[2pt]
		\end{tabular}
		\begin{tablenotes} 
			\footnotesize
			\item[1] C/S/R denote compression/spatial scaling/SDR-to-HDR reconstruction.
		\end{tablenotes}
		
	\end{table*}
	\textit{Extended LDR VQA methods} attempt to directly apply existing SDR metrics to HDR content by transforming the HDR signal into a perceptually more uniform space. Representative examples include PSNR and SSIM computed in the PQ domain, as well as the widely deployed \mbox{VMAF}~\cite{VMAF16}. Although these methods are computationally efficient and easy to deploy, they are not specifically designed to model HDR-specific visual phenomena and have been shown to generalize poorly across different HDR content types and distortion patterns~\cite{11396824,EBENEZER2024117191}.
	
	\textit{NR HDR VQA methods} assess perceptual quality without access to pristine references. \mbox{HDR-ChipQA}~\cite{EBENEZER2024117191} enhances conventional natural-scene-statistics models with HDR-specific luminance and color features, while \mbox{HIDRO-VQA}~\cite{10495705} and \mbox{CompressedVQA-HDR}~\cite{11152231} focus primarily on compressed HDR videos. Related efforts in HDR image quality assessment include distortion-aware and unified quality models developed using the UPIQ and HDRQAD datasets~\cite{Mikhailiuk22,zhou25}.
	
	While these methods have promoted the development of HDR VQA, their generalization to different camera noise and reconstruction-stage SDR-to-HDR artifacts remains limited. This motivates the construction of a more comprehensive HDR VQA benchmark, as we present in this work.
	\section{Proposed HDR VQA Database}

	\subsection{Source HDR Video Contents and Test Sequences}
	We captured a collection of 300 high-quality, distortion-free HDR10 sequences, and these videos were captured by professionals using high-end cinematic HDR video cameras. These sequences were all progressively captured at resolution 3840×2160 with the audio signal removed. The sequences were captured using Sony A7S3/A7M5, Nikon Z63/Z9 cameras. Different existing datasets with limited camera log curves when capturing, capture formats of our videos includes N-RAW (12-bit), Apple ProRes 422 HQ (10-bit) and H.265/HEVC (10-bit, S-log3/N-log) with
	50/60 fps. Then they are transformed to PQ EOTF, BT.2020 color space in the post-production process.
	
	As shown in Fig.~\ref{fig:dataset_analysis}, HDRVQD provides substantially broader and more balanced content coverage than existing HDR VQA datasets. Figure~\ref{fig:dataset_analysis}(a) shows diverse scenes covering landscapes, animals, architecture, indoor and outdoor environments, and different illumination conditions. With 300 pristine sequences, HDRVQD contains approximately $10.0\times$ more source contents than LIVE-HDR and HDRSDR-VQA. The joint t-SNE visualization in Fig.~\ref{fig:dataset_analysis}(b) further shows that HDRVQD densely covers most regions occupied by the two comparison datasets while extending into additional content regions. Moreover, HDRVQD maintains a balanced distribution of low-, moderate-, and high-motion contents ($36\%$, $35\%$, and $30\%$, respectively), whereas the comparison datasets are more biased toward high-motion content. These results demonstrate the larger scale, broader content diversity, and more balanced temporal coverage of HDRVQD. Fig.~\ref{fig:dataset_analysis}(d) demonstrates the different motion levels with optical-flow magnitude.
	
	Our distorted videos were generated by considering quality degradations at three stages of the HDR workflow. Acquisition-stage variations arise from the heterogeneous RAW/LOG capture formats and their conversion to display-referred HDR. Distribution-stage distortions include HEVC compression and spatial scaling, while reconstruction-stage distortions are introduced by SDR-to-HDR conversion algorithms. Unlike existing controlled HDR VQA datasets that predominantly focus on compression and scaling, HDRVQD jointly covers all three stages and therefore better represents the distortions encountered in practical HDR production and delivery pipelines. Following prior work~\cite{shang22}, all candidate videos were manually inspected, and perceptually distinguishable samples spanning a broad range of visual qualities were selected. The final database contains 300 pristine references and 1,800 distorted HDR videos, yielding 2,100 videos in total.
	
	For distribution-stage distortions, we used the libx265 encoder in single-pass constant-bitrate mode because of its efficiency and widespread use in streaming applications. Following the strategy adopted in previous HDR VQA studies~\cite{shang22}, the selected bitrate-resolution combinations cover a broad distortion space rather than only the most common streaming configurations. For reconstruction-stage distortions, SDR videos were converted into HDR using three representative algorithms: HDRTVNet~\cite{chen2021hdrtvnet}, HDRTVDM~\cite{Guo_2023_CVPR}, and FMNet~\cite{xu2022fmnet}. The reconstructed videos were retained at 3840$\times$2160 resolution and encoded at 15 Mbps, thereby limiting additional compression degradation and allowing the subjective scores to primarily reflect reconstruction-specific artifacts, such as inaccurate luminance expansion, color shifts, halo effects, and local exposure inconsistencies.
	
	As shown in Table~\ref{tab:distortion_comparison}, HDRVQD substantially exceeds existing datasets in scale, with 300 pristine videos, 2,100 sequences, and 37,800 subjective ratings. It also provides broader capture-format diversity and covers compression, spatial scaling, and SDR-to-HDR reconstruction distortions, offering a more comprehensive representation of practical HDR workflows.
		\begin{figure*}[!t]
		\centering
		\includegraphics[width=0.75\textwidth]{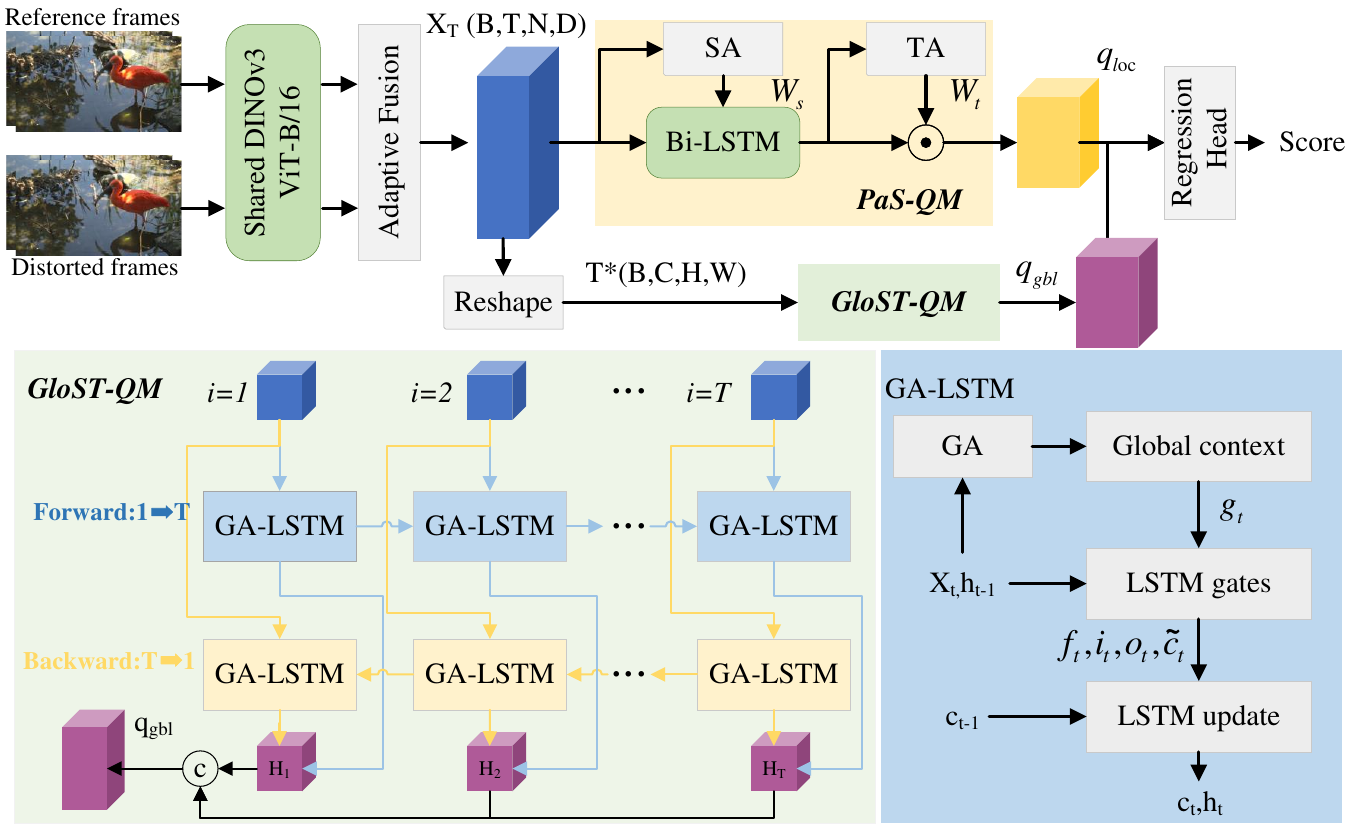}
		\caption{Framework of the proposed method. Spatial Attention (SA) and Temporal Attention (TA) generate spatial and temporal attention weights, ($W_s$) and ($W_t$), respectively. Global Attention (GA) employs a query–key–value self-attention mechanism to capture long-range dependencies and produce the global context ($g_t$). The attention-enhanced features, $g_t$, and the previous states \((h_{t-1}, c_{t-1})\) are integrated by the LSTM to generate the updated cell state \(c_t\) and hidden state \(h_t\).}  
		\label{fig:framework}
	\end{figure*}
	\subsection{Subjective Testing}
	
	The subjective experiment was conducted in a bright indoor condition. A professional 32-inch ASUS ProArt PA32UCXR monitor was used to display the HDR videos. The monitor has a native resolution of 3840$\times$2160, a peak luminance of 1,600~cd/m$^2$, and covers 99.7\% of the DCI-P3 color gamut. These specifications enable the display to reproduce bright highlights, dark regions, and wide-gamut colors that are essential for the reliable assessment of HDR content.
	
	We adopted the Absolute Category Rating with Hidden Reference (ACR-HR) protocol following ITU-R BT.500~\cite{bt500}. The 300 pristine reference videos and 1,800 distorted videos were jointly included in the experiment and presented without indicating their distortion types or reference status. Because the complete database contains 2,100 stimuli, the videos were divided into multiple sessions to avoid visual fatigue. The presentation order was independently randomized for each participant, thereby reducing possible order, content, and memory biases. In each trial, a video was first played in its entirety, followed by a rating interface. Participants evaluated the overall perceptual quality using a continuous scale ranging from 1 to 5, with five uniformly distributed semantic anchors: ``Bad,'' ``Poor,'' ``Fair,'' ``Good,'' and ``Excellent.'' The numerical score was not displayed to the participants. 
	
	More details about subjective tests and processing of subjective scores can be found in supplementary materials.

	\section{Proposed HDR VQA Method}

	\subsection{Overview}
	
	Given a distorted HDR video and its pristine reference, the proposed framework extracts patch-level features from aligned frame pairs using a shared DINOv3 ViT-B/16 backbone~\cite{simeoni2025dinov3} and adaptively fuses them into distortion-sensitive representations. PaS-QM captures local spatio-temporal distortions through bidirectional Patch Attention-LSTM and attention aggregation, while GloST-QM models global spatio-temporal dependencies using bidirectional GA-LSTMs. Their outputs are fused and mapped to the final quality score by a regression head.
	
	\subsection{DINOv3-Based Distortion Representation}
	
	
	To combine low-level structural information with high-level semantic representations, we extract patch tokens from the 3rd, 6th, 9th, and 12th transformer blocks. The multi-level representation is formulated as
	\begin{equation}
		\widetilde{\mathbf{F}}_{t}^{v}
		=
		{Concat}
		\left(
		\mathbf{F}_{t,3}^{v},
		\mathbf{F}_{t,6}^{v},
		\mathbf{F}_{t,9}^{v},
		\mathbf{F}_{t,12}^{v}
		\right),
		\quad v\in\{r,d\}.
	\end{equation}
	where r,d denote reference and distortion frames. The concatenated feature has 3,072 channels and is projected to a 768-dimensional embedding using two convolutions. After independently normalizing the reference and distorted features, we construct a full-reference distortion representation using their absolute difference, element-wise product, and cosine similarity.
	
	\subsection{Patch-aware Spatio-Temporal Quality Module}
	
	SDR-to-HDR reconstruction and compression often introduce spatially non-uniform artifacts, while camera-specific response characteristics may cause content-dependent exposure deviations; these distortions can also persist or vary discontinuously over time. To capture such localized spatio-temporal quality variations, we introduce PaS-QM, which combines bidirectional Patch Attention-LSTM modeling with spatial and temporal attention aggregation.
	
	Unlike a conventional LSTM that first pools each frame into a single vector, the proposed Patch Attention-LSTM maintains an independent recurrent state for every spatial patch. At time $t$, spatial attention is computed among all patch states:
	\begin{equation}
		\mathbf{A}_{t}
		=
		{Softmax}
		\left(
		\frac{
			\mathbf{Q}_{t}\mathbf{K}_{t}^{\mathsf{T}}
		}{\sqrt{d}}
		\right),
		\qquad
		\mathbf{C}_{t}
		=
		\mathbf{A}_{t}\mathbf{V}_{t},
	\end{equation}
	where the query, key, and value representations are generated from both the current patch features and their previous hidden states. The resulting spatial context $\mathbf{C}_{t}$ is incorporated into the input, forget, candidate, and output gates of the Patch-LSTM. Consequently, the update of each patch depends not only on its temporal history but also on the spatial relationships between different regions of the current frame.
	
	We process the patch sequence in both forward and backward temporal directions:
	\begin{equation}
		\mathbf{H}_{t}^{\mathrm{loc}}
		=
		\left[
		\overrightarrow{\mathbf{H}}_{t};
		\overleftarrow{\mathbf{H}}_{t}
		\right].
	\end{equation}
	This bidirectional formulation allows each patch representation to incorporate temporal evidence from the entire sampled video.
	
	Since different spatial regions contribute unequally to perceptual quality, a spatial attention mechanism is applied to aggregate patch representations:
	\begin{equation}
		\alpha_{t,n}
		=
		\frac{
			\exp\left(g_s(\mathbf{h}_{t,n}^{\mathrm{loc}})\right)
		}{
			\sum_{j=1}^{N}
			\exp\left(g_s(\mathbf{h}_{t,j}^{\mathrm{loc}})\right)
		},
		\qquad
		\mathbf{f}_{t}^{\mathrm{loc}}
		=
		\sum_{n=1}^{N}
		\alpha_{t,n}\mathbf{h}_{t,n}^{\mathrm{loc}}.
	\end{equation}
	The frame-level features are further processed by a bidirectional temporal LSTM to model long-range quality variations. Temporal attention then assigns larger weights to frames containing more perceptually significant degradations:
	\begin{equation}
		\beta_t
		=
		\frac{
			\exp\left(g_t(\widetilde{\mathbf{f}}_{t}^{\mathrm{loc}})\right)
		}{
			\sum_{\tau=1}^{T}
			\exp\left(g_t(\widetilde{\mathbf{f}}_{\tau}^{\mathrm{loc}})\right)
		},
		\qquad
		\mathbf{q}_{\mathrm{loc}}
		=
		\sum_{t=1}^{T}
		\beta_t\widetilde{\mathbf{f}}_{t}^{\mathrm{loc}}.
	\end{equation}
	The local quality feature $\mathbf{q}_{\mathrm{loc}}$ therefore characterizes both spatially localized distortions and their temporal evolution.
	
	\subsection{Global Spatio-Temporal Quality Module}
	
	HDR reconstruction, resolution reduction, and camera-specific imaging characteristics can introduce global degradations, such as color shifts, exposure deviations, and temporally inconsistent quality variations. To capture these video-level distortions, we introduce GloST-QM, which organizes patch features into global spatial grids and employs bidirectional GA-LSTMs to model long-range spatial-temporal dependencies, followed by global quality aggregation.
	
	The fused patch features are first rearranged into their original $14\times14$ spatial layout and projected to a lower-dimensional feature space.
	
	We then employ a two-layer bidirectional temporal GA-LSTM to process the spatial feature sequence. Each GA-LSTM cell maintains a temporal cell state and an additional spatiotemporal memory state. Its Local Adaptation Gate adjusts the recurrent update according to spatially varying illumination:
	\begin{equation}
		{\gamma}_{t}
		=
		\exp
		\left(
		\sigma
		\left(
		\phi_{\mathrm{LAG}}(\mathbf{Z}_{t})
		\right)
		\right),
	\end{equation}
	which enables the recurrent cell to adaptively respond to bright highlights, dark regions, and local illumination changes. In addition, a Global Context Block aggregates long-range spatial context and injects it into the hidden representation. GA-LSTM thus jointly models local illumination adaptation, global spatial context, and temporal illumination evolution.
	
	Forward and backward GA-LSTM representations are concatenated as
	\begin{equation}
		\mathbf{H}_{t}^{\mathrm{gbl}}
		=
		\left[
		\overrightarrow{\mathbf{H}}_{t}^{\mathrm{GA-LSTM}};
		\overleftarrow{\mathbf{H}}_{t}^{\mathrm{GA-LSTM}}
		\right].
	\end{equation}
	Similar to the local branch, spatial and temporal attention are successively applied:
	\begin{equation}
		\mathbf{f}_{t}^{\mathrm{gbl}}
		=
		\sum_{n=1}^{N}
		a_{t,n}^{\mathrm{gbl}}
		\mathbf{h}_{t,n}^{\mathrm{gbl}},
		\qquad
		\mathbf{q}_{\mathrm{gbl}}
		=
		\sum_{t=1}^{T}
		b_{t}^{\mathrm{gbl}}
		\mathbf{f}_{t}^{\mathrm{gbl}}.
	\end{equation}
	The resulting feature $\mathbf{q}_{\mathrm{gbl}}$ provides an illumination-sensitive global description complementary to the local distortion representation.
	
	\subsection{Feature Fusion and Quality Regression}
	
	The local spatiotemporal feature and global distortion-aware feature are concatenated to form the final video representation:
	\begin{equation}
		\mathbf{q}
		=
		\left[
		\mathbf{q}_{\mathrm{loc}};
		\mathbf{q}_{\mathrm{gbl}}
		\right].
	\end{equation}
	The concatenation is normalized using RMSNorm and mapped to a scalar quality score through a two-layer regression head.
	
	\section{Experiments}
	
	\subsection{Experimental Setup}
	\subsubsection{Datasets and Implementation Details. }
	There are three datasets adopted, including LIVE-HDR~\cite{shang22}, HDRSDR-VQA~\cite{chen25} and our proposed HDRVQD. LIVE-HDR comprises 310 videos from 31 distinct source sequences processed by ten different compression and resolution combinations and we utilize the MOS data under bright environment in this paper. HDRSDR-VQA database is a comprehensive collection of 558 videos includes both HDR and matched SDR versions, each subjected to various levels of compression artifacts. We only select the HDR version (279 videos, 9 different artifacts on 31 source sequences) for evaluation of HDR-VQA methods.  
	
	The proposed network is implemented on a computer with a Nvidia RTX4090 GPU with Pytorch 2.7.1 and CUDA 12.8. DINOv3 ViT-B/16~\cite{simeoni2025dinov3} with patch size P set to 16 is chosen as pre-trained model. We adopt a video preprocessing strategy similar to that used in CompressedVQA-HDR~\cite{11152231}, where one frame is sampled per second, and the spatial resolution is downsampled to a level suitable for current DNNs. 
	
	Each video frame is cropped to \(224 \times 224\) and randomly horizontally flipped with a given probability 0.5. We use AdamW optimizer with cosine annealing learning rate with the parameters $T_{max}$ and $eta_{min}$ set to 50 and 0 for 15 epochs. Learning rate and mini-batch size are set to 1e-5 and 4. During testing, each test image is randomly cropped five times, and the resulting predictions are averaged to obtain its final quality score. All experiments are repeated five times with different random seeds. For each experiment, we report the best result in the main text, and we provide the mean and variance across the five runs and more experiment results in the supplementary material. 
	
	\begin{table*}[!t]
		\centering
		\caption{Cross-dataset generalization performance in terms of SRCC, PLCC, and KRCC. Models trained on HDRVQD generalize well to existing datasets, whereas models trained on existing datasets show limited generalization to HDRVQD. } 
	\label{table:cross_dataset}
	
	\resizebox{\textwidth}{!}{%
		\begin{tabular}{lcccccccccccc}
			\toprule[2pt]
			
			Train dataset
			& \multicolumn{6}{c}{HDRVQD}
			& \multicolumn{3}{c}{LIVE-HDR}
			& \multicolumn{3}{c}{HDRSDR-VQA} \\
			
			\cmidrule(lr){2-7}
			\cmidrule(lr){8-10}
			\cmidrule(lr){11-13}
			
			Test dataset
			& \multicolumn{3}{c}{LIVE-HDR}
			& \multicolumn{3}{c}{HDRSDR-VQA}
			& \multicolumn{3}{c}{HDRVQD}
			& \multicolumn{3}{c}{HDRVQD} \\
			
			\cmidrule(lr){2-4}
			\cmidrule(lr){5-7}
			\cmidrule(lr){8-10}
			\cmidrule(lr){11-13}
			
			Methods
			& SRCC & PLCC & KRCC
			& SRCC & PLCC & KRCC
			& SRCC & PLCC & KRCC
			& SRCC & PLCC & KRCC \\
			
			\midrule
			
			CompressedVQA-HDR
			& 0.8738
			& 0.8700
			& 0.6806
			& 0.8709
			& 0.8634
			& 0.6739
			& 0.7088 & 0.7025 & 0.5196
			& 0.6848 & 0.6870 & 0.5032 \\
			
			STRA-VQA
			& 0.8423
			& 0.8315
			& 0.6472
			& 0.8780
			& 0.8429
			& 0.6833
			& 0.5674
			& 0.5736
			& 0.4085
			& 0.5706 & 0.5815 & 0.4107 \\
			
			RankDVQA
			& 0.8008
			& 0.7951
			& 0.6096
			& 0.7567
			& 0.7795
			& 0.5595
			& 0.4498 & 0.5273 & 0.3224
			& 0.4664 & 0.5444 & 0.3349 \\
			
			Ours
			& 0.8696
			& 0.8604
			& 0.6793
			& 0.8858
			& 0.8880
			& 0.6989
			& 0.7014
			& 0.7112
			& 0.5246
			& 0.6792
			& 0.6760
			& 0.5026 \\
			
			\bottomrule[2pt]
		\end{tabular}
	}
	
\end{table*}
\subsubsection{Evaluation Criteria}
We evaluate the performance of VQA models using three widely accepted metrics: Spearman Rank Order Correlation
Coefficient (SRCC), Kendall Rank Order Correlation Coefficient (KRCC) and Pearson Linear Correlation Coefficient (PLCC). SRCC and KRCC assess the monotonic relationship between predicted and subjective scores, while PLCC captures the linear correlation. 

\subsection{Experimental Results}
\subsubsection{Comparison Methods}
The compared FR VQA methods include LPIPS~\cite{zhang2018lpips}, DISTS~\cite{ding2022dists}, HDR-VQM~\cite{narwaria2015hdrvqm}, HDR-VDP-2.2~\cite{mantiuk2011hdrvdp2}, FovVideoVDP~\cite{mantiuk2021fovvdp}, ColorVideoVDP~\cite{ColorVideoVDP}, ColorVideoVDP-ML-Transformer~\cite{CVVDPML}, HDRMAX-VMAF, HDRMAX-SSIM, HDRMAX-MS-SSIM, HIDRO-VQA~\cite{10495705}, CompressedVQA-HDR~\cite{11152231}, RankDVQA~\cite{Feng_2024_WACV} and STRA-VQA~\cite{zhu2024}, in which CompressedVQA-HDR, RankDVQA and STRA-VQA are deep learning based VQA methods and others are traditional or SVM based methods. HDRMAX-VMAF, HDRMAX-SSIM, and HDRMAX-MS-SSIM were computed by applying the HDRMAX~\cite{10105991} mapping procedure followed by VMAF~\cite{li2016vmaf}, SSIM~\cite{wang2004ssim}, and MS-SSIM~\cite{wang2003msssim}, respectively.

\subsubsection{Evaluation of Proposed HDRVQD}
The quantitative results are reported in Table~\ref{table:cross_dataset}.  Models trained on HDRVQD transfer well to LIVE-HDR and HDRSDR-VQA, whereas models trained on these existing datasets exhibit substantial performance drops when evaluated on HDRVQD. For example, our method achieves SRCC values of 0.8696 and 0.8858 in the former setting, but only 0.7014 and 0.6792 in the reverse direction. These results demonstrate that HDRVQD provides broader content coverage and more diverse distortions, enabling the learning of more transferable quality representations.

\begin{table}[!t]
	\centering
	\caption{Performance comparison on HDRVQD in terms of SRCC, PLCC and KRCC.
		The best and second-best results are highlighted in
		\textcolor{red}{red} and \textcolor{blue}{blue}, respectively.}
	\label{table:overall_performance}

	\begin{tabular}{lccc}
		\toprule[2pt]
		Methods & SRCC & PLCC & KRCC \\
		\midrule
		
		DISTS             & 0.5336 & 0.5830 & 0.3864 \\
		LPIPS             & 0.5601 & 0.5824 & 0.4000 \\
		HDR-VQM           & 0.4594 & 0.4768 & 0.3188 \\
		HDR-VDP-2.2       & 0.2913 & 0.3519 & 0.1995 \\
		FovVideoVDP       & 0.4909 & 0.5389 & 0.3429 \\
		ColorVideoVDP	  & 0.5457 & 0.5867	& 0.3966 \\
		ColorVideoVDP-ML  & 0.6253 & 0.6441 & 0.4610 \\
		HDRMAX-VMAF       & 0.6162 & 0.6554 & 0.4502 \\
		HDRMAX-SSIM       & 0.5745 & 0.5883 & 0.4119 \\
		HDRMAX-MS-SSIM    & 0.6186 & 0.6745 & 0.4515 \\
		HIDRO-VQA         & 0.6193 & 0.6543 & 0.5943 \\
		CompressedVQA-HDR & 0.7833 & 0.7984 & 0.5955 \\
		RankDVQA          & 0.7126 & 0.7263 & 0.5268 \\
		STRA-VQA
		& \textcolor{blue}{0.7845}
		& \textcolor{blue}{0.8013}
		& \textcolor{blue}{0.6037} \\
		Ours
		& \textcolor{red}{0.8321}
		& \textcolor{red}{0.8503}
		& \textcolor{red}{0.6498} \\
		
		\bottomrule[2pt]
	\end{tabular}
\end{table}

\begin{table}[!t]
	\centering
	\caption{SRCC and PLCC result form the ablation experiments on HDRVQD.}
	\label{table:ablation}
	
	\begin{tabular}{lcccc}
		\toprule[2pt]
		Backbone & PaS-QM & GloST-QM & SRCC & PLCC \\
		\midrule
		
		$\checkmark$ & $\times$ & $\times$ & 0.8183 & 0.8435 \\
		$\checkmark$             & $\checkmark$ & $\times$ & 0.8239 & 0.8455 \\
		$\checkmark$           & $\checkmark$ & $\checkmark$ & 0.8321 & 0.8503 \\
		\bottomrule[2pt]
	\end{tabular}
\end{table}

\subsubsection{Evaluation of Proposed Method}

The quantitative results are reported in Table~\ref{table:overall_performance}. The proposed method presents great performance among these datasets. The proposed method achieves the best performance on HDRVQD, with SRCC, PLCC, and KRCC scores approximately 4.8\%, 4.9\%, and 4.6\% higher than the suboptimal method (STRA-VQA), respectively. More experimental results are provided in the supplementary materials.

\subsubsection{Ablation Experiments}
Table~\ref{table:ablation} presents the ablation results on the HDRVQD dataset. Adding PaS-QM improves SRCC and PLCC from 0.8183 and 0.8435 to 0.8239 and 0.8455, respectively, while further incorporating GloST-QM achieves the best performance of 0.8321 SRCC and 0.8503 PLCC. These results demonstrate that PaS-QM and GloST-QM are both effective and complementary, as they capture quality degradation from local perceptual and global spatiotemporal perspectives, respectively.

\section{Conclusion}
In this paper, we introduced HDRVQD, a large-scale subjective HDR VQA dataset that comprehensively covers distortions across the entire HDR pipeline, including acquisition, distribution, and reconstruction stages. Based on the observations of diverse HDR distortions, we further proposed an end-to-end full-reference HDR VQA framework with complementary local and global spatio-temporal quality modeling. Extensive experiments demonstrate the advantages of HDRVQD and better performance of proposed method. We believe this work can facilitate the development of more robust HDR quality assessment models and advance future HDR video processing systems.

\section{Acknowledgments}

This work was supported in part by the National Natural Science Foundation of China under Grant 62531014 and Grant 62271301, and in part by the Shanghai Science and Technology Program under Grant 22511105200.

\bibliography{aaai2027}

\clearpage
\appendix
\setcounter{secnumdepth}{2}
\setcounter{figure}{0}
\setcounter{table}{0}
\setcounter{equation}{0}
\renewcommand{\thefigure}{S\arabic{figure}}
\renewcommand{\thetable}{S\arabic{table}}
\renewcommand{\theequation}{S\arabic{equation}}
\renewcommand{\theHfigure}{supp.\arabic{figure}}
\renewcommand{\theHtable}{supp.\arabic{table}}
\renewcommand{\theHequation}{supp.\arabic{equation}}
\twocolumn[{
    \begin{center}
        {\Large\bfseries Supplementary Material}
    \end{center}
}]

\begin{figure*}[!t]
	\centering
	\includegraphics[width=0.8\textwidth]{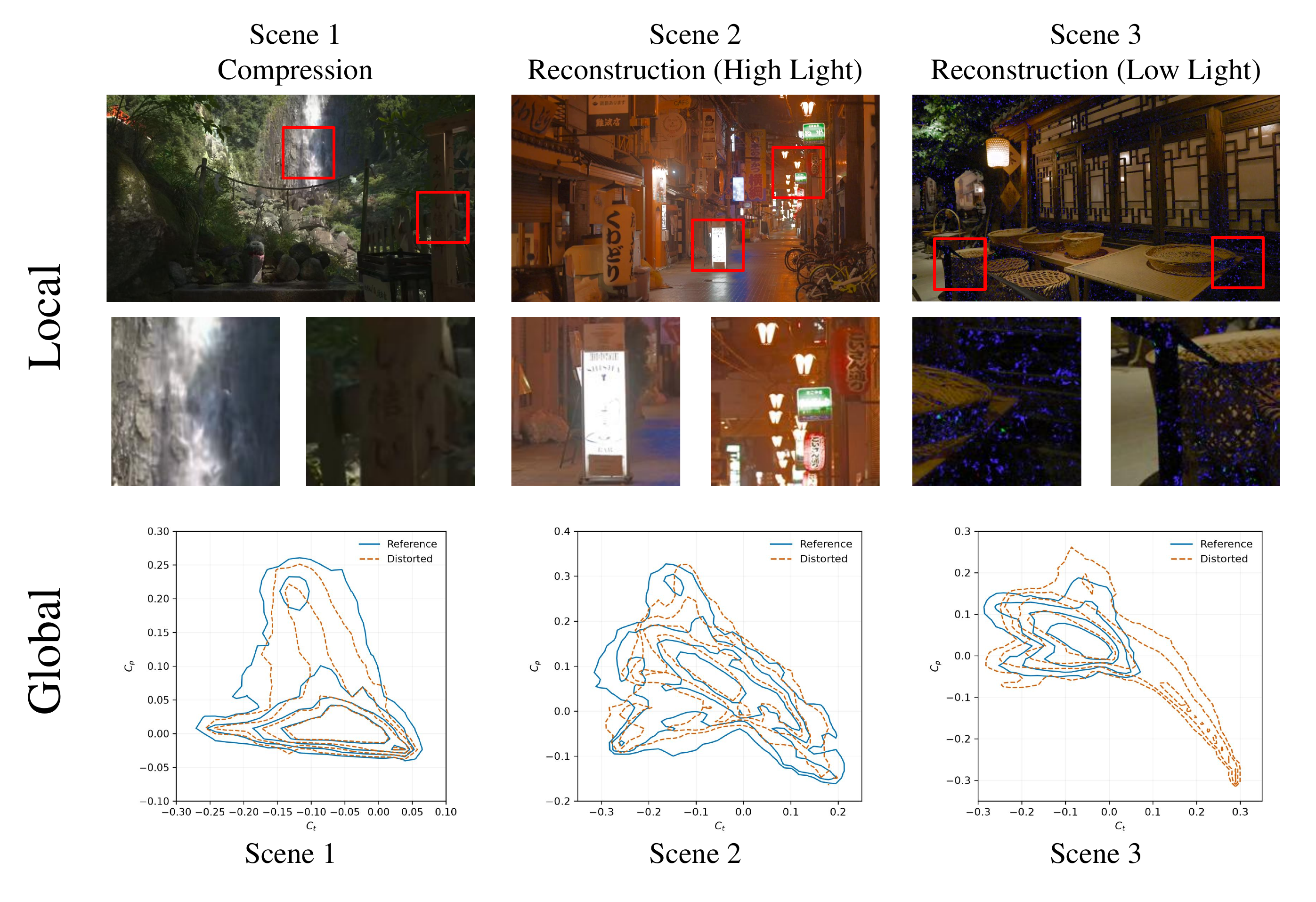}
	\caption{Analysis of local and global distortions in HDR Videos.}
	\label{supp:fig:local_global}
\end{figure*}
\begin{figure*}[!t]
	\centering
	\includegraphics[width=0.8\textwidth]{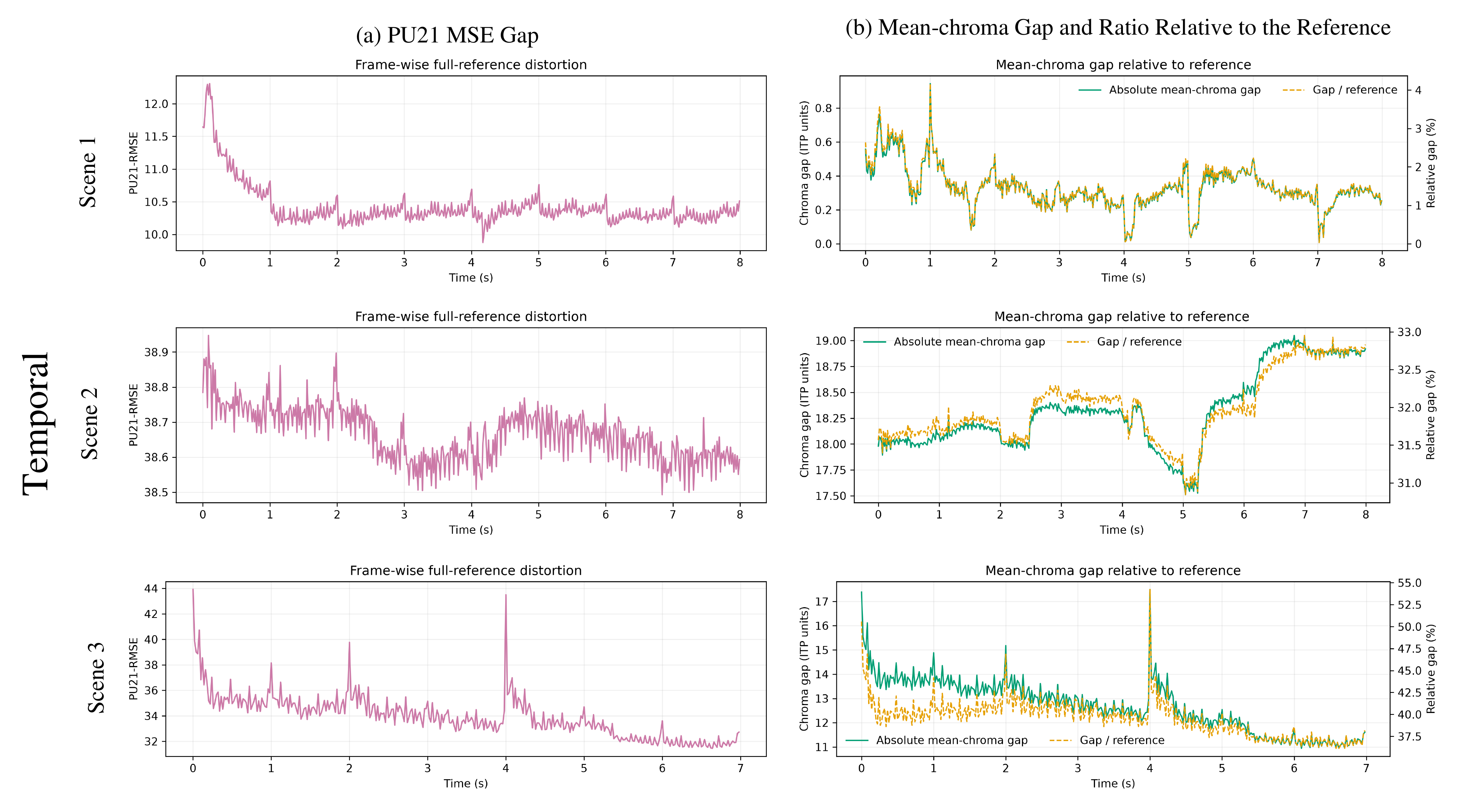}
	\caption{Analysis of local and global distortions in HDR Videos.}
	\label{supp:fig:temporal}
\end{figure*}
\begin{table*}[!t]
	\begin{center}
		\caption{Performance comparison on the HDRVQD, HDRSDR-VQA, and
			LIVE-HDR databases in terms of SRCC, PLCC, and KRCC.
			For each database, the best and second-best results are highlighted in
			\textcolor{red}{red} and \textcolor{blue}{blue}, respectively.
			The superscripts $+$, $++$, $*$, and $-$ denote results reported in
			\cite{11152231}, \cite{10495705}, \cite{shang24}, and
			\cite{wang2026fdimfeaturedistancebasedgenericvideo}, respectively.}
		\label{supp:table:overall_performance}

		\resizebox{\textwidth}{!}{
			\begin{tabular}{lccccccccc}
				\toprule[2pt]
				& \multicolumn{3}{c}{HDRVQD}
				& \multicolumn{3}{c}{HDRSDR-VQA}
				& \multicolumn{3}{c}{LIVE-HDR} \\
				
				\cmidrule(lr){2-4}
				\cmidrule(lr){5-7}
				\cmidrule(lr){8-10}
				
				Methods
				& SRCC & PLCC & KRCC
				& SRCC & PLCC & KRCC
				& SRCC & PLCC & KRCC \\
				\toprule[1pt]

				DISTS
				& 0.5336 & 0.5830 & 0.3864
				& 0.6729\textsuperscript{+}
				& 0.6546
				& 0.5046\textsuperscript{+}
				& 0.8497\textsuperscript{-}
				& 0.8637\textsuperscript{-}
				& -- \\
				
				LPIPS
				& 0.5601 & 0.5824 & 0.4000
				& 0.6900\textsuperscript{+}
				& 0.6706\textsuperscript{+}
				& 0.5075\textsuperscript{+}
				& 0.8339\textsuperscript{-}
				& 0.8600\textsuperscript{-}
				& -- \\
				
				HDR-VQM
				& 0.4594 & 0.4768 & 0.3188
				& 0.3093 & 0.3536 & 0.2411
				& 0.6315\textsuperscript{*}
				& 0.6144\textsuperscript{*}
				& -- \\
				
				HDR-VDP-2.2
				& 0.2913 & 0.3519 & 0.1995
				& 0.3886 & 0.4569 & 0.2872
				& 0.6472\textsuperscript{*}
				& 0.6254\textsuperscript{*}
				& -- \\
				
				FovVideoVDP
				& 0.4909 & 0.5389 & 0.3429
				& 0.5336 & 0.3988 & 0.4089
				& 0.5996 & 0.6047 & -- \\
				
				HDRMAX-VMAF
				& 0.6162 & 0.6554 & 0.4502
				& 0.8866 & 0.8813 & 0.7004
				& 0.8693\textsuperscript{*}
				& 0.8256\textsuperscript{*}
				& -- \\
				
				HDRMAX-SSIM
				& 0.5745 & 0.5883 & 0.4119
				& 0.8646 & 0.8791 & 0.6719
				& 0.8435 &	0.8121 & -- \\

				HDRMAX-MS-SSIM
				& 0.6186 & 0.6745 & 0.4515
				& 0.8627 & 0.8811 & 0.6667
				& 0.8456 & 0.8138 & -- \\
				
				HIDRO-VQA
				& 0.6193 & 0.6543 & 0.5943
				& 0.6661 & 0.7032 & 0.5319
				& \textcolor{blue}{0.8930}\textsuperscript{++}
				& {0.8773}
				& -- \\
				
				CompressedVQA-HDR
				& 0.7833 & 0.7984 & 0.5955
				& \textcolor{red}{0.9197}\textsuperscript{+}
				& \textcolor{red}{0.9348}\textsuperscript{+}
				& {0.7498}\textsuperscript{+}
				& 0.8267
				& 0.8377
				& -- \\
				
				RankDVQA
				& 0.7126 & 0.7263 & 0.5268
				& 0.9176 & \textcolor{blue}{0.9211} & \textcolor{blue}{0.7624}
				& 0.7704 & 0.7560 & -- \\
				
				STRA-VQA
				& \textcolor{blue}{0.7845}
				& \textcolor{blue}{0.8013}
				& \textcolor{blue}{0.6037}
				& 0.9022	&0.8911	&0.734
				
				& 0.8628&\textcolor{blue}{0.9084}	 & -- \\
				
				Ours
				& \textcolor{red}{0.8321}
				& \textcolor{red}{0.8503}
				& \textcolor{red}{0.6498}
				& \textcolor{blue}{0.9183}
				& {0.9038}
				& \textcolor{red}{0.7801}
				& \textcolor{red}{0.9249}
				& \textcolor{red}{0.9162}
				& -- \\
				
				\bottomrule[2pt]
			\end{tabular}
		}
	\end{center}
\end{table*}

\begin{table*}[t]
	\centering
	\caption{Cross-dataset performance comparison. For each database, the best and second-best results are highlighted in \textcolor{red}{red} and \textcolor{blue}{blue}, respectively.}
	\label{supp:tab:cross_dataset_comparison}
	
	\begin{tabular}{lcccccc}
		\toprule[2pt]
		Train dataset
		& \multicolumn{3}{c}{LIVE-HDR}
		& \multicolumn{3}{c}{HDRSDR-VQA} \\
		
		\cmidrule(lr){2-4}
		\cmidrule(lr){5-7}
		
		Test dataset
		& \multicolumn{3}{c}{HDRSDR-VQA}
		& \multicolumn{3}{c}{LIVE-HDR} \\
		
		\cmidrule(lr){2-4}
		\cmidrule(lr){5-7}
		
		Method
		& SRCC & PLCC & KRCC
		& SRCC & PLCC & KRCC \\
		\midrule[1pt]
		
		CompressedVQA-HDR
		& 0.8406 & 0.8284 & \textcolor{blue}{0.6567}
		& \textcolor{blue}{0.8775} & \textcolor{blue}{0.8680} & \textcolor{blue}{0.6964} \\
		
		STRA-VQA
		& \textcolor{blue}{0.8456} & \textcolor{red}{0.8448} & 0.6510
		& 0.8126 & 0.7984 & 0.6129 \\
		
		RankDVQA
		& 0.7189 & 0.7223 & 0.5271
		& 0.7622 & 0.7534 & 0.5683 \\
		
		Ours
		& \textcolor{red}{0.8575}
		& \textcolor{blue}{0.8304}
		& \textcolor{red}{0.6604}
		& \textcolor{red}{0.9047}
		& \textcolor{red}{0.8848}
		& \textcolor{red}{0.7286} \\
		
		\bottomrule[2pt]
	\end{tabular}
\end{table*}
\section{More Distortion Analysis}
\subsection{Local Distortion Analysis}
As illustrated in Figure~\ref{supp:fig:local_global} local part, the block-based nature of video coding often introduces pronounced compression artifacts within localized regions. Moreover, imperfections in SDR-to-HDR reconstruction algorithms can produce conspicuous anomalous pixels in low-light regions and severe visual artifacts in high-light regions. These localized degradations significantly affect perceptual quality and pose challenges for accurate HDR video quality assessment.
\subsection{Global Distortion Analysis}
For global distortions, we investigate the chromaticity distribution to reveal the overall color inconsistencies induced by HDR-related distortions.
As illustrated in Figure~\ref{supp:fig:local_global} global part, we convert each reference and distorted HDR frame into the ICtCp color space~\cite{baylon2015response} and aggregate the $C_t$ and $C_p$ components over all frames and sampled spatial locations. Specifically, for $V\in\{R,D\}$, the two-dimensional chromatic histogram is computed as
\begin{equation}
	H_{V}(i,j)
	=
	\sum_{n=1}^{N}
	\sum_{\mathbf{x}\in\mathcal{S}_n}
	\mathbb{I}
	\left[
	C^{V}_{t,n}(\mathbf{x})\in\mathcal{B}^{t}_{i}
	\right]
	\mathbb{I}
	\left[
	C^{V}_{p,n}(\mathbf{x})\in\mathcal{B}^{p}_{j}
	\right],
\end{equation}
where $N$ is the number of frames, $\mathcal{S}_n$ denotes the sampled pixels
in frame $n$, and $\mathcal{B}^{t}_{i}$ and $\mathcal{B}^{p}_{j}$ are the
histogram bins along the $C_t$ and $C_p$ dimensions. For visualization, the
histogram is logarithmically compressed and normalized as
\begin{equation}
	\widetilde{H}_{V}(i,j)
	=
	\frac{\log\left(1+H_{V}(i,j)\right)}
	{\max_{p,q}\log\left(1+H_{V}(p,q)\right)}.
\end{equation}

These observations demonstrate that both compression and SDR-to-HDR reconstruction can lead to substantial global distortions, highlighting the necessity of effectively modeling global perceptual degradations in HDR video quality assessment.
\subsection{Temporal Distortion Analysis}
Temporal variations of distortion play a crucial role in HDR video quality perception, as inconsistent degradations across frames may introduce noticeable temporal artifacts. Since pixel-wise errors measured in a perceptually uniform domain can effectively reflect luminance-related quality degradation, we analyze the temporal evolution of HDR distortion using the PU21-based full-reference metric~\cite{azimi2021pu21}. Specifically, we first map the HDR luminance of each frame into the perceptually uniform PU21 domain. For the $n$-th frame, the full-reference distortion is computed as
\begin{equation}
    \begin{aligned}
        MSE_{\mathrm{PU21}}(n)
        &= \frac{1}{|\Omega|}
        \sum_{\mathbf{x}\in\Omega} \\
        &\quad{}\times\left(
        PU21\!\left(Y^D_n(\mathbf{x})\right)
        - PU21\!\left(Y^R_n(\mathbf{x})\right)
        \right)^2
    \end{aligned}
\end{equation}
where $Y^R_n$ and $Y^D_n$ denote the reference and distorted HDR luminance,
respectively. We further visualize
$RMSE_{\mathrm{PU21}}(n)=\sqrt{MSE_{\mathrm{PU21}}(n)}$
over time to characterize the temporal fluctuation of global luminance distortion.

In addition to luminance inconsistency, temporal variations in chromatic information can also contribute to perceptual degradation in HDR videos. Therefore, we further analyze frame-wise chromatic distortion by measuring the average chromatic magnitude in the ICtCp color space:

\begin{equation}
	\begin{aligned}
		\overline{C}^{V}_n
		&=
		\frac{720}{|\Omega|}
		\sum_{\mathbf{x}\in\Omega}
		\sqrt{
			\left(\frac{C^{V}_{t,n}(\mathbf{x})}{2}\right)^2
			-
			\left(C^{V}_{p,n}(\mathbf{x})\right)^2
		},
		\\
		&\qquad V\in\{R,D\}.
	\end{aligned}
\end{equation}
The frame-wise chromatic discrepancy and its relative magnitude are then defined as
\begin{equation}
	\Delta C_n
	=
	\left|
	\overline{C}^{D}_n-\overline{C}^{R}_n
	\right|,
	\qquad
	\rho_n
	=
	\frac{\Delta C_n}{\overline{C}^{R}_n}\times 100\%.
\end{equation}
The temporal trajectories of $\overline{C}^{R}_n$, $\overline{C}^{D}_n$, $\Delta C_n$, and $\rho_n$ are visualized to reveal the evolution of global chromatic distortion over time.

Finally, as illustrated in Figure~\ref{supp:fig:temporal}, the PU21 MSE curves of all scenes show considerable frame-wise fluctuations, suggesting that HDR distortions exhibit strong temporal dynamics rather than remaining constant over time. Moreover, Scenes 2 and 3 present particularly severe chromatic variations, further demonstrating that global color distortions can undergo substantial temporal changes. This analysis highlights the necessity of incorporating temporal distortion characteristics into HDR video quality assessment. 
\subsection{Motivation for Model Design}

The above analysis reveals that HDR video distortions exhibit distinct characteristics across local, global, and temporal dimensions. Local distortions are mainly caused by reconstruction errors and compression artifacts, requiring fine-grained spatial modeling to capture localized quality degradation. Meanwhile, global distortions manifest as color inconsistency and temporal fluctuations, indicating the necessity of modeling long-range spatio-temporal dependencies. These observations motivate us to design a quality representation framework that jointly considers local details and global variations.

Based on these insights, we propose a Patch-aware Spatio-Temporal Quality Module (PaS-QM) and a Global Spatio-Temporal Quality Module (GloST-QM). Specifically, PaS-QM focuses on localized artifacts by performing bidirectional patch-wise temporal modeling and spatial-temporal feature aggregation, while GloST-QM captures global quality variations through holistic spatio-temporal dependency modeling. By integrating complementary local and global representations, the proposed framework effectively characterizes complex HDR video distortions for accurate quality assessment.

\section{More Experimental Results}

\subsection{Evaluation of Proposed Method}
Table~\ref{supp:table:overall_performance} presents a comprehensive comparison of the proposed method with conventional image-quality metrics, HDR-specific quality metrics, and learning-based VQA methods on the HDRVQD, HDRSDR-VQA, and LIVE-HDR databases. Among the eight reported dataset--metric combinations, our method achieves the best performance in six, ranks second in one, and ranks third in the remaining one, demonstrating the strongest overall performance among the compared methods.

On HDRVQD, the proposed method achieves SRCC, PLCC, and KRCC values of 0.8321, 0.8503, and 0.6498, respectively, ranking first across all three evaluation criteria. Compared with the second-best STRA-VQA, our method yields absolute improvements of 0.0476, 0.0490, and 0.0461 in SRCC, PLCC, and KRCC, respectively. The consistent gains across all correlation measures indicate that the proposed model can effectively capture the complex perceptual effects introduced by diverse HDR content and multiple types of quality degradation.

On HDRSDR-VQA, our method achieves the highest KRCC of 0.7801 and the second-best SRCC of 0.9183. Its SRCC is only 0.0014 lower than the best result obtained by CompressedVQA-HDR, while its KRCC exceeds the second-best RankDVQA by 0.0177. Although the PLCC of 0.9038 ranks third on this database, it remains competitive with the leading methods. These results, particularly the superior KRCC, demonstrate the effectiveness of our method in preserving the subjective quality ordering of HDR videos.

On LIVE-HDR, the proposed method achieves the best SRCC and PLCC values of 0.9249 and 0.9162, respectively. It surpasses the corresponding second-best results by 0.0319 in SRCC and 0.0078 in PLCC, indicating that the proposed model can accurately predict the perceptual quality of authentically distorted HDR videos.

Overall, the proposed method consistently achieves high correlations across databases with different content distributions and distortion characteristics. Its leading performance in six of the eight evaluation settings demonstrates its effectiveness and robustness for HDR video quality assessment.

\begin{table}[t]
	\centering
	\caption{Computational-complexity comparison of different HDR-VQA methods. Parameters and FLOPs are reported in millions (M) and billions (G), respectively.}
	\label{supp:table:complexity}
	\setlength{\tabcolsep}{5pt}
	\begin{tabular}{lccc}
		\toprule[2pt]
		{Method}
		& {Params.}
		& {FLOPs}
		& {Inference Time} \\
		\midrule[1pt]
		Com-VQA & 87.24 M  & 961.28 G & 95.51 ms \\
		STRA-VQA          & 415.17 M & 133.01 G & 13.87 ms \\
		RankDVQA          & 3.26 M   & 52.34 G  & 13.12 ms \\
		Ours     & 121.72 M & 558.31 G & 70.86 ms \\
		\bottomrule[2pt]
	\end{tabular}
		\begin{tablenotes} 
		\footnotesize
		\item[1] Com-VQA denotes CompressedVQA-HDR.
	\end{tablenotes}
	
\end{table}

\subsection{Cross Dataset Comparison}
Table~\ref{supp:tab:cross_dataset_comparison} reports the cross-dataset performance obtained by training each model on one database and directly evaluating it on the other without fine-tuning. When trained on LIVE-HDR and tested on HDRSDR-VQA, the proposed method achieves the best SRCC and KRCC values of 0.8575 and 0.6604, respectively, together with the second-best PLCC of 0.8304. In the reverse setting, where the models are trained on HDRSDR-VQA and tested on LIVE-HDR, our method consistently ranks first across all three metrics, achieving an SRCC of 0.9047, a PLCC of 0.8848, and a KRCC of 0.7286. Compared with the corresponding second-best results, these values provide improvements of 0.0272, 0.0168, and 0.0322, respectively. Overall, the proposed method obtains the best result in five of the six cross-dataset comparisons and the second-best result in the remaining one. These results demonstrate its strong cross-dataset generalization ability and indicate that the learned quality representations are robust to variations in content and distortion distributions across different HDR databases.
\subsection{Complexity}
All methods were evaluated using an input tensor of size $1\times8\times3\times224\times224$ on a workstation equipped with an Intel Core Ultra 7 265K CPU, an NVIDIA GeForce RTX 5080 GPU with 16~GB memory, and 32~GB DDR5-6000 RAM. The parameter count, FLOPs, and inference time were measured under the same configuration to ensure a consistent comparison.

As shown in Table~\ref{supp:table:complexity}, our method contains 121.72 million parameters and requires 558.31 GFLOPs, with an inference time of 70.86~ms. Compared with CompressedVQA-HDR, it reduces FLOPs by approximately 41.9\% and inference time by 25.8\%. Although it is more computationally demanding than the lightweight STRA-VQA and RankDVQA, the additional cost mainly arises from the DINOv3 backbone and the proposed local and bidirectional global-temporal modeling modules. Combined with its superior prediction performance, the proposed method achieves a reasonable balance between computational complexity and HDR quality-assessment accuracy.
\subsection{Performance Across Multiple Random Seeds}
\label{supp:sec:multiple_seeds}

To assess the variability associated with random seeds, we repeat each
experiment five times using different random seeds. While the main text
reports the best observed results, this section presents the mean and
standard deviation (SD) across the five runs.

Table~\ref{supp:tab:hdrvqd_five_seeds} summarizes the results on HDRVQD.
The proposed method achieves the highest mean SRCC, PLCC, and KRCC,
with values of 0.8290, 0.8486, and 0.6484, respectively.
Compared with the strongest baseline for each metric, these results
represent absolute improvements of 0.0488, 0.0507, and 0.0531.
Our method also exhibits the smallest standard deviation across all
three metrics among the compared methods, indicating lower sensitivity
to the choice of random seed on this benchmark.
These results show that the performance advantage of the proposed
method persists when evaluated across multiple runs.

\begin{table*}[t]
	\centering
	\caption{Performance on HDRVQD across five random seeds.
		Results are reported as mean $\pm$ standard deviation.
		The highest mean for each metric is highlighted in bold.
		Higher values indicate better performance.}
	\label{supp:tab:hdrvqd_five_seeds}
	\begin{tabular}{lccc}
		\toprule
		Method & SRCC & PLCC & KRCC \\
		\midrule
		CompressedVQA-HDR
		& $0.7802 \pm 0.008$
		& $0.7956 \pm 0.008$
		& $0.5904 \pm 0.008$ \\
		RankDVQA
		& $0.7055 \pm 0.015$
		& $0.7187 \pm 0.019$
		& $0.5196 \pm 0.012$ \\
		STRA-VQA
		& $0.7751 \pm 0.015$
		& $0.7979 \pm 0.012$
		& $0.5953 \pm 0.012$ \\
		Ours
		& $\mathbf{0.8290} \pm 0.005$
		& $\mathbf{0.8486} \pm 0.007$
		& $\mathbf{0.6484} \pm 0.007$ \\
		\bottomrule
	\end{tabular}
\end{table*}

\subsection{Cross-Dataset Generalization with Comparable Dataset Sizes}
\label{supp:sec:size_controlled_transfer}

To examine whether the transfer performance of HDRVQD-trained models
persists when the datasets have comparable sizes, we reduce HDRVQD
and conduct an additional cross-dataset evaluation.
We denote HDRVQD, LIVE-HDR, and HDRSDR-VQA by $H$, $L$, and $S$,
respectively. The size-controlled setting contains 310, 310, and
279 videos from $H$, $L$, and $S$, respectively.
Source content is kept disjoint between training and evaluation.
Each model is trained on the source dataset and directly evaluated
on the target dataset without target-domain fine-tuning.
All results are reported as mean $\pm$ SD across five random seeds.

As shown in Table~\ref{supp:tab:size_controlled_transfer}, models trained
on the reduced HDRVQD retain strong transfer performance.
For $H \rightarrow L$, CompressedVQA-HDR achieves the highest mean
SRCC and PLCC, while our method ranks second with values of
0.8128 and 0.7933, respectively.
For $H \rightarrow S$, STRA-VQA achieves the highest mean scores,
followed by our method with an SRCC of 0.8732 and a PLCC of 0.8673.
These results demonstrate that HDRVQD remains a useful training
source even after its size is reduced to a level comparable
to the other datasets.

In the reverse directions, the proposed method achieves the highest
mean SRCC and PLCC for both $L \rightarrow H$ and $S \rightarrow H$.
Specifically, it obtains SRCC/PLCC values of 0.6825/0.6906 and
0.7337/0.7365, respectively.
For every compared method, transfer from HDRVQD to LIVE-HDR or
HDRSDR-VQA yields higher mean correlations than the corresponding
reverse transfer.
This directional asymmetry suggests that HDRVQD presents a more
challenging transfer target under the evaluated settings.
Together, these observations support the value of HDRVQD for
learning transferable HDR quality representations, while showing
that its transfer performance persists when dataset sizes
are made comparable.

\begin{table*}[t]
	\centering
	\caption{Cross-dataset performance with comparable dataset sizes
		and source-disjoint training and evaluation.
		$H$, $L$, and $S$ denote HDRVQD, LIVE-HDR, and HDRSDR-VQA,
		containing 310, 310, and 279 videos in this setting, respectively.
		An arrow indicates the training-to-test direction.
		Results are reported as mean $\pm$ standard deviation across
		five random seeds. The highest mean in each column is
		highlighted in bold.}
	\label{supp:tab:size_controlled_transfer}
	\small
	\begin{tabular}{lcccc}
		\toprule
		& \multicolumn{2}{c}{$H \rightarrow L$}
		& \multicolumn{2}{c}{$H \rightarrow S$} \\
		\cmidrule(lr){2-3}
		\cmidrule(lr){4-5}
		Method & SRCC & PLCC & SRCC & PLCC \\
		\midrule
		CompressedVQA-HDR
		& $\mathbf{0.8616} \pm 0.012$
		& $\mathbf{0.8404} \pm 0.011$
		& $0.8267 \pm 0.011$
		& $0.8148 \pm 0.007$ \\
		STRA-VQA
		& $0.7112 \pm 0.014$
		& $0.7065 \pm 0.020$
		& $\mathbf{0.8930} \pm 0.004$
		& $\mathbf{0.8845} \pm 0.007$ \\
		RankDVQA
		& $0.7780 \pm 0.047$
		& $0.7619 \pm 0.065$
		& $0.7023 \pm 0.031$
		& $0.6886 \pm 0.031$ \\
		Ours
		& $0.8128 \pm 0.011$
		& $0.7933 \pm 0.015$
		& $0.8732 \pm 0.008$
		& $0.8673 \pm 0.005$ \\
		\midrule
		& \multicolumn{2}{c}{$L \rightarrow H$}
		& \multicolumn{2}{c}{$S \rightarrow H$} \\
		\cmidrule(lr){2-3}
		\cmidrule(lr){4-5}
		Method & SRCC & PLCC & SRCC & PLCC \\
		\midrule
		CompressedVQA-HDR
		& $0.6788 \pm 0.008$
		& $0.6825 \pm 0.008$
		& $0.7052 \pm 0.010$
		& $0.7339 \pm 0.009$ \\
		STRA-VQA
		& $0.6306 \pm 0.005$
		& $0.6502 \pm 0.005$
		& $0.5797 \pm 0.007$
		& $0.6084 \pm 0.012$ \\
		RankDVQA
		& $0.4157 \pm 0.011$
		& $0.3367 \pm 0.023$
		& $0.4098 \pm 0.027$
		& $0.3937 \pm 0.049$ \\
		Ours
		& $\mathbf{0.6825} \pm 0.010$
		& $\mathbf{0.6906} \pm 0.012$
		& $\mathbf{0.7337} \pm 0.008$
		& $\mathbf{0.7365} \pm 0.011$ \\
		\bottomrule
	\end{tabular}
\end{table*}

\subsection{Generalization to Reconstruction and Compression Distortions}
\label{supp:sec:distortion_transfer}

To further examine generalization across different distortion
categories, we train the models on HDRVQD and evaluate them
separately on an SDR-to-HDR reconstruction test set
(denoted by $R$) containing 60 videos and a compression
test set (denoted by $C$) containing 300 videos.
The trained models are directly applied to the two test sets
without target-domain fine-tuning.
Table~\ref{supp:tab:distortion_transfer} reports the mean and standard
deviation across five random seeds.

The proposed method achieves the highest mean SRCC, PLCC, and KRCC
on both test sets.
On the ITM test set, our method obtains an SRCC of 0.5818,
a PLCC of 0.6536, and a KRCC of 0.4184, exceeding the strongest
baseline by 0.0972, 0.0592, and 0.0738, respectively.
These improvements indicate that the learned representations
capture quality degradations associated with SDR-to-HDR
reconstruction more effectively than the compared baselines.
Nevertheless, correlations on ITM remain lower than those on
the compression test set for all methods, indicating that
reconstruction-related quality degradations remain challenging
in this evaluation.

On the compression test set, the proposed method achieves
SRCC, PLCC, and KRCC values of 0.8742, 0.8902, and 0.6999,
respectively.
The corresponding absolute improvements over the strongest
baseline for each metric are 0.0340, 0.0388, and 0.0449.
Our method also exhibits the smallest standard deviation in SRCC
and KRCC and matches the lowest standard deviation in PLCC.
Overall, these results support the effectiveness of the proposed
method on both reconstruction and compression distortions
when trained on HDRVQD.

\begin{table*}[t]
	\centering
	\caption{Generalization of HDRVQD-trained models to SDR-to-HDR
		reconstruction and compression distortions.
		$R$ denotes the reconstruction test set containing 60 videos, and $C$
		denotes the compression test set containing 300 videos.
		Results are reported as mean $\pm$ standard deviation across
		five random seeds. The highest mean for each metric is
		highlighted in bold.}
	\label{supp:tab:distortion_transfer}
	\resizebox{\textwidth}{!}{%
		\begin{tabular}{lcccccc}
			\toprule
			& \multicolumn{3}{c}{SDR-to-HDR Reconstruction ($R$)}
			& \multicolumn{3}{c}{Compression ($C$)} \\
			\cmidrule(lr){2-4}
			\cmidrule(lr){5-7}
			Method
			& SRCC & PLCC & KRCC
			& SRCC & PLCC & KRCC \\
			\midrule
			CompressedVQA-HDR
			& $0.4846 \pm 0.048$
			& $0.5944 \pm 0.038$
			& $0.3446 \pm 0.037$
			& $0.8402 \pm 0.007$
			& $0.8511 \pm 0.006$
			& $0.6550 \pm 0.008$ \\
			RankDVQA
			& $0.3736 \pm 0.039$
			& $0.4380 \pm 0.020$
			& $0.2576 \pm 0.033$
			& $0.7860 \pm 0.010$
			& $0.7830 \pm 0.018$
			& $0.5945 \pm 0.008$ \\
			STRA-VQA
			& $0.4065 \pm 0.039$
			& $0.4220 \pm 0.037$
			& $0.2869 \pm 0.034$
			& $0.8323 \pm 0.004$
			& $0.8514 \pm 0.006$
			& $0.6518 \pm 0.006$ \\
			Ours
			& $\mathbf{0.5818} \pm 0.039$
			& $\mathbf{0.6536} \pm 0.025$
			& $\mathbf{0.4184} \pm 0.032$
			& $\mathbf{0.8742} \pm 0.002$
			& $\mathbf{0.8902} \pm 0.006$
			& $\mathbf{0.6999} \pm 0.003$ \\
			\bottomrule
		\end{tabular}%
	}
\end{table*}

\section{More VQA Database Details}
\begin{table}[t]
	\centering
	\caption{Resolution, bitrate, and HDR reconstruction settings used to generate distorted videos.}
	\label{supp:tab:distortion_settings}
	\begin{tabular}{cccc}
			\toprule[2pt]
			No. & Resolution & \shortstack{Bitrate\\(Mbps)}
			& \shortstack{HDR reconstruction\\algorithm} \\
			\toprule[1pt]
			1 & 3840$\times$2160 & 15  & -- \\
			2 & 3840$\times$2160 & 6   & -- \\
			3 & 3840$\times$2160 & 3   & -- \\
			4 & 1920$\times$1080 & 9   & -- \\
			5 & 1920$\times$1080 & 6   & -- \\
			6 & 1920$\times$1080 & 1   & -- \\
			7 & 1280$\times$720  & 4.6 & -- \\
			8 & 1280$\times$720  & 2.6 & -- \\
			9 & 960$\times$540   & 2.2 & -- \\
			\toprule[1pt]
			10 & 3840$\times$2160 &15 & HDRTVNet \\
			11 & 3840$\times$2160 & 15 & HDRTVDM \\
			12 & 3840$\times$2160 & 15 & FMNet \\
			\bottomrule[2pt]
		\end{tabular}

\end{table}

\subsection{Test Sequences}
Our dataset contains several distortions from compression, resolution and SDR-to-HDR reconstruction. Using the x265 codec and scaling tools in FFMPEG, we constructed 9 distorted video sequences from each source sequence, mixing various bitrates and resolutions. To reflect the HDR video streaming practice, we picked several bitrate and resolution combinations. The bitrate and resolution settings were chosen to guarantee that the distorted videos created are perceptually distinguishable and span a wide range of perceptual quality. The final bitrate and resolution settings are shown in Table~\ref{supp:tab:distortion_settings}. The database has
four spatial resolutions, and the 4K resolution and the 1080p resolution contain three bitrates, mimicking
the bitrate ladders used in HDR video streaming. For SDR-to-HDR reconstruction, three methods are utilized to present different types of HDR reconstruction distortions.

\subsection{Subjective Testing}
\paragraph{Apparatus and Viewing Conditions.}
The subjective experiment was conducted under a controlled bright indoor viewing condition. A professional 32-inch ASUS ProArt PA32UCXR monitor was used to display the HDR videos. The monitor has a native resolution of $3840\times2160$, a peak luminance of 1,600~cd/m$^2$, and covers 99.7\% of the DCI-P3 color gamut, enabling the faithful reproduction of bright highlights, dark regions, and wide-gamut colors required for HDR quality assessment. The ambient illumination was maintained at approximately 200~lux, and the viewing distance was fixed at approximately $1.5H$, where $H$ denotes the height of the active display area. The background illumination, display settings, and seating position were kept consistent across all experimental sessions to reduce the influence of environmental variations.

\paragraph{Participants and Training.}
A total of 21 participants with normal or corrected-to-normal visual acuity were recruited for the experiment. All participants provided informed consent and were unaware of the video-generation settings, distortion configurations, and research hypotheses. Before the formal experiment, each participant received standardized instructions explaining the experimental objective, playback procedure, scoring interface, and rating criteria. A five-minute warm-up session was then conducted using additional HDR videos that were independent of and excluded from the proposed database. These training videos covered representative HDR-related distortions and a sufficiently broad quality range, allowing the participants to become familiar with the perceptual characteristics of HDR degradations and the use of the rating scale. The scores collected during training were not included in the subsequent analysis, and the formal experiment began only after the participants had fully understood the evaluation procedure.
\begin{figure*}[!t]
	\centering
	\includegraphics[width=0.8\textwidth]{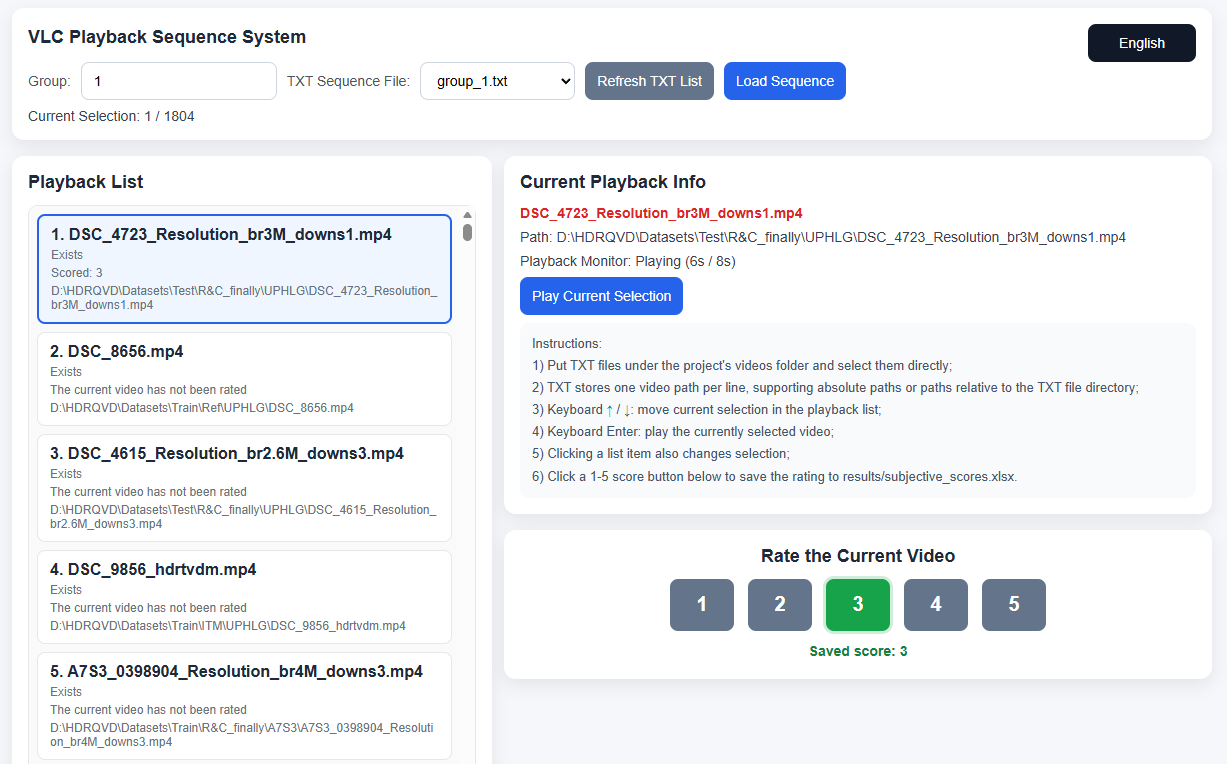}
	\caption{The customized playback and scoring interface used in the subjective experiment. The left panel presents the predefined test sequence and rating status, the upper-right panel displays the playback information of the current HDR video, and the lower-right panel provides the five-point discrete quality-rating scale.}
	\label{supp:fig:page}
\end{figure*}
\paragraph{Subjective-Test Protocol.}
We adopted the Absolute Category Rating with Hidden Reference (ACR-HR) protocol following ITU-R BT.500~\cite{bt500}. The complete database, comprising 300 pristine reference videos and 1,800 distorted videos, was included in the subjective experiment. The reference and distorted videos were presented together without explicitly revealing their reference status or distortion categories. After each video had been played in its entirety, the participant evaluated its overall perceptual quality using a five-point discrete scale: 1 (\emph{Bad}), 2 (\emph{Poor}), 3 (\emph{Fair}), 4 (\emph{Good}), and 5 (\emph{Excellent}). Because the database contains 2,100 stimuli, the videos were divided into multiple sessions to mitigate visual fatigue. Each formal session lasted approximately 15 minutes, with scheduled breaks between consecutive sessions. The presentation order was independently randomized for each participant to reduce potential order, content, and memory biases.

\paragraph{Playback and Scoring Interface.}
Figure~\ref{supp:fig:page} shows the customized VLC-based interface developed for stimulus playback and subjective-score collection. Before each session, a predefined and randomized test sequence was loaded from a TXT file. The left panel displayed the playback sequence, current selection, and rating status of each stimulus, while the upper-right panel provided the playback status and progress of the current video. After viewing a stimulus, the participant assigned a quality score using the five rating buttons in the lower-right panel. The selected score was highlighted and saved together with the corresponding video and session information. The integration of sequence management, playback monitoring, rating-status tracking, and score recording within a single system ensured consistent stimulus presentation and reliable collection of subjective ratings.

During the formal experiment, information that could reveal the distortion settings, such as the resolution, bitrate, and processing configuration contained in the video filenames, was hidden from the participants to avoid introducing prior knowledge or subjective bias into their quality judgments.

\paragraph{Data Processing}

A total of 37,800 raw opinion scores were collected for the 2,100 HDR videos. Under the group-wise stimulus assignment, each of the 21 participants evaluated 1,800 videos, while each video received 18 independent ratings. Following the general post-screening recommendations of ITU-R BT.500~\cite{bt500}, we performed score-level outlier detection using a two-sided leave-one-out Student's $t$-test with a significance level of $\alpha=0.05$. Specifically, for a candidate score $s_{ij}$ assigned by participant $i$ to video $j$, the mean $\mu_{j,-i}$ and sample standard deviation $\sigma_{j,-i}$ were calculated from the remaining $n_{j,-i}=17$ scores. The corresponding test statistic was computed as
\begin{equation}
	t_{ij} =
	\frac{s_{ij}-\mu_{j,-i}}
	{\sigma_{j,-i}\sqrt{1+1/n_{j,-i}}}.
\end{equation}
A score was identified as an outlier when its two-sided $p$-value was lower than 0.05, equivalently when it fell outside the 95\% prediction interval
\begin{equation}
	\mu_{j,-i}
	\pm
	t_{0.975,n_{j,-i}-1}
	\sigma_{j,-i}
	\sqrt{1+\frac{1}{n_{j,-i}}}.
\end{equation}
This procedure identified 1,879 individual outlying scores, corresponding to 4.97\% of all collected ratings. After removing these scores, 35,921 effective opinion scores remained, with each video retaining between 14 and 18 valid ratings. No complete participant record was discarded; the screening was performed independently at the individual-score level.

The mean opinion score (MOS) of video $j$ was subsequently calculated by averaging its retained ratings:
\begin{equation}
	\mathrm{MOS}_{j}
	=
	\frac{1}{N_j}
	\sum_{i=1}^{N_j} s_{ij},
\end{equation}
where $N_j$ denotes the number of valid ratings remaining for video $j$. Assuming that the effective ratings follow a Student's $t$-distribution, the 95\% confidence interval of each MOS can be estimated as
\begin{equation}
	\mathrm{CI}_{j}^{95\%}
	=
	\mathrm{MOS}_{j}
	\pm
	t_{0.975,N_j-1}
	\frac{\sigma_j}{\sqrt{N_j}},
\end{equation}
where $\sigma_j$ is the sample standard deviation of the retained scores.

\end{document}